# Hybridizing Large Language Models and Ontologies for the Automated Generation of XR Learning Scenarios

Gabrielle Caneval[a], Alex Gabriel[a,*]

[a] Université de Lorraine, ERPI, F-5400 Nancy, France

gabrielle.caneval@univ-lorraine.fr

alex.gabriel@univ-lorraine.fr

## Abstract

The growing adoption of eXtended Reality (XR) in the field of training has sparked interest in automating the creation of pedagogically grounded, semantically structured learning scenarios in order to overcome the technical limitations of users who do not have programming skills. As existing authoring tools often fall short of meeting the needs of educators, however the emergence of generative Artificial Intelligence (GenAI), when combined with structured data such as knowledge graphs and ontologies, offers a promising path toward the automated generation of XR learning scenarios prior to activity implementation. To investigate how this process can be conducted effectively, this study explores the hybridization of Large Language Models (LLMs) and ontologies as a means to automatically generate knowledge graphs tailored to XR training use cases. We compare three approaches, prompt engineering, retrieval-augmented generation, and fine-tuning, using structured prompts about the description of the learning context and a brief description of the output expectation. The generated ontologies are evaluated qualitatively (based on domain-specific modeling criteria). The results suggest retrieval-augmented generation improves semantic fidelity and structural coherence, with implications for AI-assisted authoring tools in immersive learning environments.

**Keywords:** Extended Reality, Large Language Model, Ontologies, Fine-Tuning, Retrieval-Augmented Generation

Corresponding Author
Email: alex.gabriel@univ-lorraine.fr

# 1. INTRODUCTION

Immersive technologies such as Virtual, Augmented, and Mixed Reality (collectively referred to as XR) offer promising pedagogical benefits, including knowledge acquisition, improved task-completion efficiency, and a substantial enhancement of learner motivation and satisfaction (Burke et al., 2025; Freina & Ott, 2015; Huang & Tseng, 2025; Kavanagh et al., 2017; Rojas-Sánchez et al., 2023). Despite these advantages, XR learning scenarios encounter several obstacles. The gap between potential benefits and practical implementation remains (Shen et al., 2025). Many platforms that facilitate content creation still require a certain degree of technical skill and often lack the pedagogical adaptability needed for diverse learning contexts (Dengel et al., 2022). Furthermore, key limitations—such as inauthentic learning environments, high development costs, and usability or technical challenges—have been identified (Ashtari et al., 2020; Burke et al., 2025; Nebeling & Speicher, 2018).

End-User Development (EUD) represents a promising approach to bridge the above-mentioned gap. By providing methods, techniques and tools that enable non-professional software developers to create, modify or extend a software artefact (Lieberman et al., 2006), EUD reduces dependence on specialized programming skills through intuitive, low-code authoring platforms. This contrasts with conventional programming platforms and game engines such as Unity, Unreal Engine, WebXR, ARCore, ARKit, which demand substantial technical expertise or development resources (Meccawy, 2022; Shen et al., 2025), although it is worth noting the efforts made with the introduction of node-based programming. A continuum exists between systems that require only minimal programming knowledge and those offering fully ready-to-use XR environments (Meccawy, 2022). Some studies have investigated leveraging XR environments themselves to facilitate XR content creation (Cavallo & Forbes, 2019; Nebeling et al., 2018; Prouzeau et al., 2020; Qian et al., 2022); once a virtual environment has been established, other works have examined methods for capturing and reproducing the actions of designers or experts (Howie & Gilardi, 2021; Limbu et al., 2019; Nebeling et al., 2020; Richard et al., 2021). Research on visual scripting via block-based programming or model-based system engineering also contributes to this field (Barrón-Estrada et al., 2025; Gabriel et al., 2024; L. Zhang & Oney, 2020). Example include IN-Tiles and there VR nuggets (Horst et al., 2020) or even Xareus (Gramoli et al., 2025), which combine multiple approaches. To structure the design process of XR experiences with modular blocks, ontological methods have been developed to capture and represent training domains as well as to model actions and interactions within virtual environments for training (Youcef et al., 2021) or serious game (Dragoni et al., 2015). Similar ontological modeling has also been explored in digital twin and Industry 4.0 contexts (Adwernat et al., 2020; Havard et al., 2017; Tu et al., 2023).

Alongside research on XR authoring tools, the advent of generative artificial intelligence (AI)—particularly Large Language Models (LLMs)—has transformed how complex tasks can be approached. By selecting an appropriate model for a specific task, users with limited technical backgrounds can now perform actions that were previously reserved for experts. This has led to the emergence of AI-powered assistants, such as code-generation tools (Kazemitabaar et al., 2024; Okuda & Amarasinghe, 2023), and a variety of AI-based development environments (e.g., Claude code[1], Cursor[2]) as well as non-developer-oriented tools like Google AI studio[3], which generate functional applications from prompts and images. It opens new perspective relative to end user development of XR content as illustrated by explorative experiments (Alkhayat et al., 2024; Gabriel, 2025; Linares-Pellicer et al., 2025). However, the use of LLMs is not without limitations. Indeed, they are frequently subject to the phenomenon of hallucination (Bai et al., 2024), especially when applied to specialized tasks or large contexts. To mitigate these constraints, incorporating complementary information or implementing system-level modifications within LLMs could improve the semantic and structural coherence of generated content. A promising approach involves integrating ontologies and knowledge graphs with LLMs (Fang et al., 2023; Frey et al., 2024; Gabriel, 2025; Meyer et al., 2024; Susanti & Färber, 2024).

On one hand, ontologies can contribute to the organization and structuring of information, as well as to semantic interoperability and communication among different stakeholder teams (Gabriel, 2024; Youcef et al., 2021). On the other hand, ontologies and knowledge graphs appear to offer solutions for addressing structural inconsistencies, hallucinations, and the lack of interpretability in LLM outputs (Fang et al., 2023; Frey et al., 2024; Koohborfardhaghighi et al., 2024). They can formalize the various interactions possible within a virtual environment, align these interactions with the capabilities of the visualization device, and constrain the outputs generated by an LLM employed in automated content creation. An earlier exploratory experiment conducted by Gabriel (Gabriel, 2025) used a single LLM model and a relatively simple prompting strategy. Further research has to be done to answer the following research question: could the hybridization of ontologies and LLMs provide a relevant solution for the automated creation of XR scenarios?

To address this, the paper first reviews the relevant literature, then proposes a methodology for constructing and evaluating such hybrid approaches. The results are subsequently presented and discussed, including an assessment of their limitations and implications for future research.

# 2. LITERATURE REVIEW

## 2.1 Literature Review Methodology

To position this study within the relevant scientific context, a literature review was performed using a funnel approach. Initially, the domains of immersive content generation, ontological modeling, and generative AI were examined pairwise to identify their convergences and divergences. Then, the intersection of both three topics was examined all together to focus on the automation of ontology generation tailored to XR scenarios.

For each intersection, specific keywords (Appendix A1) were defined, covering terms associated with generative artificial intelligence, immersive environments, and ontological approaches. Searches were conducted in major scientific databases—ACM Digital Library,

[1] Anthropic Claude code website: https://claude.com/product/claude-code (visited on 12/12/2025)

[2] Cursor website: https://cursor.com/ (visited on 12/12/2025)

[3] Google AI studio website: https://aistudio.google.com/apps (visited on 12/12/2025)

arXiv, SpringerLink, and IEEE Xplore—restricting queries to publication titles to ensure direct relevance.

A temporal filter was applied for works that combine AI and XR, starting from 2022, the year of ChatGPT’s public release by OpenAI. No temporal restriction was imposed on the Ontologies + XR intersection to capture earlier foundational contributions. The literature was done between April and May 2025, excluding the work published after May 2025 from this former literature review. The resulting review of each pairwise domains exploration is illustrated by Figure 1, highlighting the loss when applying respective eligibility filters based on title evaluation.

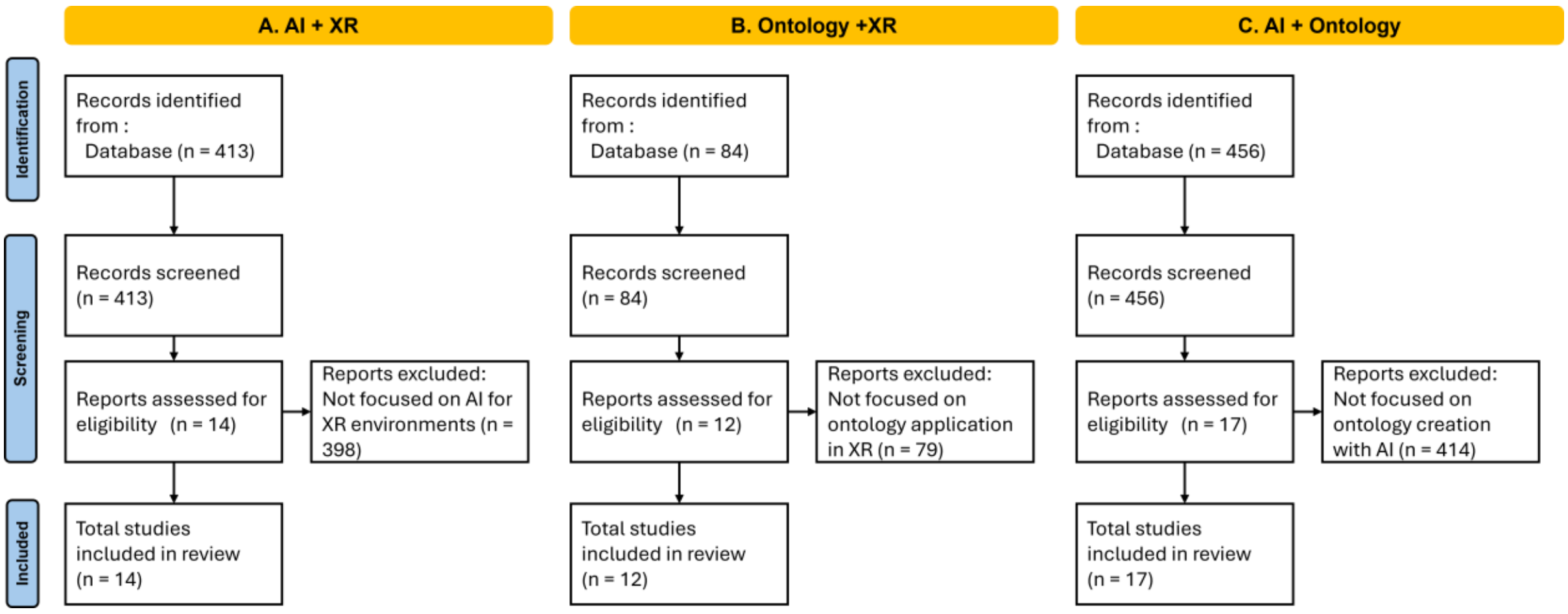

*Figure 1. PRISMA flow diagram of each pairwise domains combination*

## 2.2 Results of the literature review

### 2.2.1 AI-Assisted XR Content Generation

Only fourteen meet the requirements relative to AI-Assisted XR content generation. AI and XR are presented as recently converging fields that bring quantitative benefits (Patel et al., 2023). Among works that present this convergence in general terms (Asra & Wickramarathne, 2024; Balushi et al., 2024; Bosser et al., 2025; Kuo et al., 2025; Patel et al., 2023; Rasch et al., 2025), the most recurrent notion is the adaption of the immersive experience through interface (Rasch et al., 2025) or interaction modification (Bosser et al., 2025; Kuo et al., 2025) as well as training content generation (Balushi et al., 2024; Bihari et al., 2024).The upcoming experimental work identified in the literature review is coherent.

XR content can be generated from various inputs such text, voice, or images. A first line of research focuses on text-based approaches, where XR environments are generated from textual prompts (Chen et al., 2025; Teixeira et al., 2024). While these methods show promise, AI-Powered 360 Panoramas has some limitations in term of realism, coherence and especially interactivity (Teixeira et al., 2024) that is characteristic of skybox-based environment. LLMER framework use prompt to generate interactive object in a virtual environment using VR headset (Chen et al., 2025). This work rise research avenue relative to the identification of the most suitable AI model for XR tasks, the generation of 3D model if those download from models library are not satisfying as well as identify strategy that allow the creation of behavior and interaction through code generation without adding latency and generating bug (Chen et al., 2025). This work is also representative of works that explore voice-based interactions where speech is transcribed into text through speech-to-text models and then the text is used as prompt to an LLM that generate content (Chen et al., 2025). This raise issues relative to the understanding by the model of the reference made by the user concerning the environment (Behravan & Gračanin, 2025; Chen et al., 2025). It is notably addressed by the implementation of Vision Language Models with captured images of their surroundings (Behravan et al., 2025). It is representative to multimodal approaches that combines text, audio, spatial data objects position, images and even videos (Deng, 2024) to generate 3D objects, interaction (Chen et al., 2024) or customized 360 panorama (Wen, 2025). A challenge is the reduction of the GPU usage when using AI models in XR application (Behravan & Gračanin, 2025).

Beyond extending the interaction in XR by creating 3D assets or create animation in real time that is coherent with surrounding environment or multimedia inputs using generative AI, one article worked on the creation and adaption of instructional content that will be visualized in AR to learn working process (Bihari et al., 2024). The AR headset is considered as an acquisition system that capture instructor movement and speech, as well as environment to generate instructional material that would be later experienced by the trainee according to three level of assistance: guided, assisted, unassisted (Bihari et al., 2024).

Among the reviewed articles, only those about LLMER framework (Chen et al., 2025) explicitly addressed data structuration before sending it to a generative AI model to improve reliability of the results. They specified that JSON was used to structure behavior generation without any further detail about the usage of a particular semantic.

## 2.2 Semantic Structuring of XR Environments

Although, it was not mentioned by any of the article that mixed AI and XR, scientific literature also addressed the question of semantic to describe XR experience. According to the literature review pipeline illustrated by Figure 1 B, twelve publications was identified at the intersection of ontology and XR. One of the ambitions of XR is to represent environments that behave partially or totally as the reality. From this perspective, ontology which is a modelling tool that produce a shared and common understanding of a domain, also contribute to standardize terminology for representing actions taking place in Virtual Environment and the knowledge domain associated (Youcef et al., 2021). According to (Flotyński, 2020), ontologies are mostly used to represent 3D content in XR environments, more precisely to describe 3D content metadata and to model and represent 3D content. Among the twelve articles identified in our literature review, few only address 3D content issues as the classroom reproduction using knowledge graph (Xuesong et al., 2009). Actually, the closest works were among digital twin applications, where ontology was used to describe combination of systems and there position and interaction in a virtual environment as INNOVAS (Havard et al., 2017) or TwinXR (Tu et al., 2023) that both aim to ease the creation of XR operation guide connected with cyber-physic systems. This is based on the idea that ontology can automate part of the XR application code development. It is also illustrated by (Djordjevic et al., 2019) that tested it through two case studies electronic guide to university students and smart home application.

Digital twin and cyber-physical system integration to XR thought ontology notably according to their interoperability features. A use case demonstrated this interoperability interest through the visualization of cadastral information using augmented reality after they have processed accordingly thanks to the ontology (Rowland et al., 2022). A conceptual framework addresses also this question of interoperability applied to design review (Adwernat et al., 2020).

Another application of ontology within XR application, which is the most frequent among reviewed articles, is training structuration and modeling (Dragoni et al., 2015; Flotyński, 2020;

Gómez et al., 2025; J. Wang et al., 2023; Xuesong et al., 2009; Youcef et al., 2021). The common aspect is that they all try to formalize through an ontology the knowledge domain relative to learning and complete it with skills to be acquired as ophthalmic surgery (Youcef et al., 2021), emergency procedures (Dragoni et al., 2015; Gómez et al., 2025), industrial operations (J. Wang et al., 2023), or service guide (Flotyński, 2020).

From a standard perspective, very few articles among those identified mentioned standard. It can be noted that the conceptual framework suggested by (Adwernat et al., 2020) aimed to use ontology to comply with documentation and traceability requirements demanded by IEC 61160 or ISO 9001. It also mentioned the RAMI 4.0 which is an architecture model that is founded on the IEC 62890, IEC 62264, and IEC 61512 (Nagorny et al., 2020). It is the only article that mentioned standards but not directly about XR. Yet there is indeed a standard that directly addresses the issue of information modeling for XR applications in training: IEEE ARLEM (IEEE Standard Association, 2021). This is all the more surprising given that a significant portion of the identified research focuses on XR for training and learning, and that no recent studies mention it.

This literature illustrates the interest and the potential of using ontologies in combination with XR to contribute to system interoperability as well as knowledge modeling for facilitating software development coherently with the interaction induced by the environment simulated and even the user behavior. It is notably what is experimented when an ontology is used to model user-environment interaction in VR exhibitions (Javdani Rikhtehgar et al., 2024). The E-XR approach to create explorable XR environments goes far beyond with the design of a 4-layers architecture that bring together behavior model of the XR components, link model of the of XR components, explorable XR environments development pipeline & exploration methods (Javdani Rikhtehgar et al., 2024). The resulting XR environment can programmatically explored with request and reasoning on possible events and states. A limit remains regarding the effort it requires to create the domain ontology, the events and that states that will serve as foundation for all the other layers.

## 2.3 AI–Ontology Coupling: Existing Approaches

It is commonly accepted that ontology design and knowledge graph constitution is time consuming. Some research work explores the usage of connectionist AI to produce ontologies and knowledge graph. As illustrated by Figure 1 C, the literature review applied lead to the identification of 17 relevant articles. Due to the research query design, all the articles mention, in one way or another, the use of an LLM. In fact, knowledge graph and ontology engineering involve a set of tags along the life cycle of knowledge graphs, and of ontologies such as ontology modeling (i.e., construction), ontology population (i.e., creating a knowledge graph with the given ontology as schema), ontology extension and modification, and ontology alignment (Ratta, 2025; Shimizu & Hitzler, 2024). For each of these tasks, LLM can contribute to something (Ratta, 2025; Shimizu & Hitzler, 2024).

Experimental works as shown various benefits of LLM-ontology coupling. The LLM has shown to being able to create an ontology and instantiate it accurately (Trajanoska et al., 2023) using the ChatGPT. Another work had similar conclusion relative with a model o1-preview from OpenAI. It was able to produce highest percentage of competencies questions that is coherent with a given ontology than previous methods of even novice ontology modellers (Lippolis, Saeedizade, Keskisärkkä, et al., 2025).

In order to evaluate the performance and the quality of the results produced by the combination of LLM and ontologies, some studies have discussed evaluation methods. A common way to evaluate is the usage of OntOlogy Pitfall Scanner (OOPS!) (Poveda-Villalón et al., n.d.) but is can be completed by a qualitative analysis of the accuracy, completeness, and conciseness of the generated ontology as well as logical consistency by an expert (Lippolis, Saeedizade, Keskisärkkä, et al., 2025). Eighteen principles were suggested to structure the qualitative analysis (Trajanoska et al., 2023). Automation of knowledge graph generation can lead to the generation of isolated elements as noted in (Trajanoska et al., 2023) which can be evaluated as superfluous elements. The rate of superfluous elements, i.e., superfluous named classes, object properties, and data properties by dividing the number of superfluous elements by the total of that element (Lippolis, Saeedizade, Keskisärkkä, et al., 2025).

Among these work, different approaches were adopted to contribute to the knowledge graph engineering: structured prompting, retrieval-augmented generation (RAG) and fine tuning.

Structured prompting for the generating knowledge graph can be illustrated by the prompting techniques: Memoryless CQbyCQ and Ontogenia (Lippolis, Saeedizade, Keskisärkkä, et al., 2025) which combine sub-task decomposition prompting and metacognitive prompting. Quite similarly, the three-phase framework Extract-Define-Canonicalize also implement few-shot prompting for triplet extraction, and generating the definition of the ontology’s relations (B. Zhang & Soh, 2024). For its part, iText2KG method adopted a zero shot approach but guided by a user-defined blueprint that outlines the key components to extract (Lairgi et al., 2024). The AutoKG adopt an iterative dialogue with the user and implemented multiple agents where there task performance were tested according to zero or one-shot strategy (Zhu et al., 2024).

Some works experimented the combination of prompt based approach completed with other method such as sentence transformer to perform alignment with existing relation in other ontology (B. Zhang & Soh, 2024) or specially trained graph decoder in the perspective to directly generate triplet (Ding et al., 2023).

The second strategy relies on retrieval-augmented generation (RAG), grounding model outputs in existing ontologies or knowledge bases to improve semantic consistency. Examples include ontology-grounded KG construction under Wikidata (Feng et al., 2024), domain-centric retrieval (Wawrzik et al., 2024), adaptive hybrid architectures (Q. Wang et al., 2025), and graph-based reasoning frameworks (Tan et al., 2025).

A third direction is supervised fine-tuning, which embeds structural rules directly into model weights. Applications include ontology engineering (Mateiu & Groza, 2023), domain-specific generation (Lippolis, Saeedizade, Keskisarkka, et al., 2025), ontology learning pipelines (Fathallah et al., 2025), unified KG construction frameworks (J. Zhang et al., 2025), and full fine-tuning projects such as TechGPT-2.0 (J. Wang et al., 2024) .

Together, these contributions illustrate a continuum: from prompts and RAG—which are lightweight solutions—to finely tuned models and hybrid frameworks for generating ontologies and knowledge bases. It is worth noting that most of these studies have compared different large language model (LLM) architectures or different prompting strategies, and sometimes both.

## 2.4 An Underexplored Triad: AI, Ontologies, and XR

Despite growing interest in both AI-assisted content generation and ontology-based XR modeling, the intersection of all three domains (AI, ontologies, and XR) remains largely unexplored. Among 52 reviewed publications, none of them explicitly address this triad.

# 3. RESEARCH PROBLEM AND HYPOTHESIS

While LLMs are increasingly used to generate content from natural language inputs, few studies have investigated their capacity to produce formally structured ontologies. Furthermore, training and learning is an important application of XR, none work was identified on the transformation of pedagogical scenario descriptions into knowledge graph regarding a defined ontology. It remains an open challenge, especially since no consensus has yet emerged on how such structuring can be achieved in a fully automated manner.

Several strategies have emerged from the above literature review:

- Prompt Engineering, where LLMs are guided using manually crafted templates or reasoning chains
- Retrieval-Augmented Generation (RAG), which supplements LLMs with external structured knowledge (e.g., ontology segments, Wikidata) to anchor outputs in reusable semantic patterns
- Supervised Fine-Tuning, where models are trained on paired natural language and ontology examples to learn accurate mappings

These techniques have shown promise in other domains, but no systematic comparison has been conducted in the specific context of XR instructional scenario generation. This gap has therefore led to the following research question: Which hybridization strategy between AI and ontologies is most effective in generating semantically valid and XR-compatible knowledge graph from free-text learning scenarios?

Drawing on the findings of Saeedizade and Blomqvist (Saeedizade & Blomqvist, 2024), we hypothesize that methods enriched with structured context outperform prompt-only approaches in terms of formal correctness and semantic coherence.

# 4. METHODOLOGY

This section details the experimental framework used to evaluate hybrid strategies for generating turtle (.ttl) ontologies from XR learning scenario descriptions. It presents the technical setup, the three generation methodologies (Prompt Engineering, RAG, Fine-Tuning), the structured input format, and a dual evaluation protocol (quantitative and qualitative).

## 4.1 Experimental Data

### 4.1.1 Input Data

The first set of data used in this study consisted of structured prompts. Designed in a homogeneous way, they ensured comparability across methods. Each prompt followed a common structure with three descriptive fields:

- Pedagogical objective of the activity
- Target audience

- Textual description of the XR scenario

Depending on the method under evaluation, specific adjustments were introduced:

- Explicit reasoning steps in the case of Chain-of-Thought (CoT)
- Injection of contextual content for Retrieval-Augmented Generation (RAG)

In this experiment, the overall objective of the prompt, structured into two sections (system and user), was to guide the LLM toward a specific theme (laser cutting activity) and, through instructions of varying detail, to shape its output so that it converges toward a structure comparable to the reference graph generated in compliance with the ARLEM standard (IEEE 1589-2020).

The second type of data corresponded to manually created ontologies. More specifically, ten ontologies were built to describe XR scenarios involving various devices (3D printer, waterjet cutter, etc.). In line with the ARLEM standard (IEEE 1589-2020), these ontologies were created with Protégé (v5.6.5) and used in two ways:

- For RAG: serving as contextual corpus, dynamically injected into prompts after vectorization with FAISS
- For fine-tuning: used as supervised examples in the form of triplets aligning system_message, user_prompt, and ontology_output (ontology scripts)

The choice of this standard stems from its status as an international reference for XR pedagogical activity modeling, providing a structured, interoperable, and recognized framework for immersive scenario representation.

An additional scenario (laser cutting), also constructed in compliance with ARLEM standard (IEEE 1589-2020), was initially intended for quantitative evaluation using F1 score. As this metric proved unsuitable for our context, the scenario was excluded from numerical results but still used as complementary support for analysis and discussion.

### 4.1.2 Output Data

The expected outputs (the ontologies generated by the models) were scripts in Turtle (.ttl) format representing a laser-cutting XR scenario. They were expected to converge toward ARLEM standards to ensure coherence, interoperability, and pedagogical validity.

## 4.2 Technical Environment and Methodological Constraints

### 4.2.1 Software and Hardware Environment

Experiments were conducted on Windows 11 within Visual Studio Code, using PyTorch, Hugging Face Transformers, and FAISS for RAG implementation. Data and jupyter notebook of the experiment have been made available on SoftwareHeritage[4]. Hardware consisted of a workstation with an NVIDIA RTX 4090 GPU (16 GB VRAM). While high-end, this configuration was quickly limited by data size and model complexity.

[4] Resources related to this experiment : swh:1:dir:2af197647683d3a93b96a0a16cebcfe28d1859f5

### 4.2.2 Input Data Constraints

Input ontologies averaged 45,000 characters. These RDF/OWL graphs had already been reduced to fit computational constraints, but further reduction would have led to critical information loss. This constraint strongly impacted the models’ ability to process sequences without GPU memory saturation.

### 4.2.3 Hardware Constraints and Limitations

The input size quickly saturated GPU memory (16 GB VRAM), leading to “Out of Memory” errors. To bypass these, inference was shifted to CPU, causing longer runtimes and occasional RAM overflows. Advanced optimizations (4-bit quantization, Flash Attention, segmented CUDA allocation) were tested but failed on the longest sequences. These limitations directly influenced methodological choices.

### 4.2.4 Methodological Impact

Model selection focused on two Hugging Face open-weight architectures, chosen for their balance between performance, context capacity, and compatibility with local hardware:

- mistralai/Mistral-Nemo-Instruct-2407
- deepseek-ai/DeepSeek-Coder-V2-instruct

All were identically parameterized for inference. Although Llama-3.1-8B-Instruct was tested, CPU inference times exceeded 48h per scenario, making it unrealistic.

As a result, hardware constraints and input size limited the diversity of configurations explored: 1-shot/2-shot settings and Llama were excluded. The study thus focused on 0-shot and CoT configurations, better adapted to the available resources.

## 4.3 Compared Methods

Due to hardware constraints, 1-shot and 2-shot configurations could not be systematically tested. The study therefore focused on two main variants:

- 0-shot: generation without examples, used as a baseline.
- CoT: reasoning step by step before output generation.

These were applied across three model configurations: baseline, with RAG, and fine-tuned.

### 4.3.1 Prompt Engineering on Baseline Models

The model was used without external context or prior adaptation, serving as a negative control to evaluate intrinsic capacity to generate coherent ontologies from XR scenario descriptions. Both 0-shot and CoT variants were applied.

### 4.3.2 Prompt Engineering with RAG

Models were coupled with a RAG pipeline. A FAISS vector index was built from one manually standardized ontology, enabling retrieval of relevant RDF segments injected into prompts to improve graph precision. Both 0-shot and CoT variants were tested.

### 4.3.3 Prompt Engineering with Fine-Tuned Model

In the third configuration, LoRA-based fine-tuning was applied on a reduced corpus of ten supervised examples encoded in JSONL triplets (system_message, user_prompt, ontology_output). LoRA froze base weights while training low-rank adapters, reducing memory cost and limiting overfitting on a small corpus. At inference, 0-shot and CoT variants were again applied.

## 4.4 Evaluation Protocol

Initially, evaluation included both a quantitative analysis (precision, recall, F1 against reference graphs) and a qualitative analysis. Quantitative evaluation proved unsuitable: semantically valid outputs scored near zero whenever terminology or granularity diverged. Thus, only qualitative assessment was retained.

### 4.4.1 Qualitative Evaluation

Adapted from Saeedizade & Blomqvist (2024) (Saeedizade & Blomqvist, 2024), the evaluation assessed two complementary dimensions:

- Form (structural dimension): graph organization, clarity of class/property hierarchy, and readability of labels. This verified construction quality, coherence, and absence of formal errors.
- Content (semantic and pedagogical dimension): fidelity to XR scenarios, accurate representation of actions, conditions, and outcomes, and ability to support training objectives in immersive contexts.

Table 2 details the evaluation grid. Weighting reflects the relative importance of each criterion: fundamental aspects of validity and coherence (syntax, logic, interoperability) received higher weights (2), while readability and pedagogical richness were moderately weighted (1–1.5).

***Table 2.*** *Qualitative evaluation grid for ontologies generated from XR scenarios*

| CRITERION | MEANING | ACCEPTANCE CRITERION (VALID = 1) | REJECTION CRITERION (NOT VALID = 0) | WEIGHT |
| --- | --- | --- | --- | --- |
| 1. Syntactic validity of Turtle format | Turtle code is valid and parsable for XR. | Correct triples, prefixes declared, no errors. | Syntax errors, malformed triples. | 2 |
| 2. Presence of an owl:Ontology declaration | Unique declaration defining the ontology. | A single declaration :TrainingScenario a owl:Ontology. | Absence or multiple declarations. | 2 |
| 3. Use of standard OWL/RDF prefixes | Standard prefixes ensure interoperability. | Prefixes owl:, rdf:, rdfs:, xsd: declared. | Missing or non-standard prefixes. | 2 |
| 4. Definition of domains and ranges for each property | Properties include domain/range for OWL compliance. | All properties include rdfs:domain and rdfs:range. | At least one property without domain/range. | 2 |
| 5. Readability and annotation of classes and properties | Classes/properties (beyond instructions) are annotated for readability. | Each class/property has clear rdfs:label and rdfs:comment. | Ambiguous names or missing annotations. | 1.5 |
| 6. Representation of the main activity in the XR scenario | A central pivot class for the XR activity. | A class such as :Activity groups actions/instructions. | No central class defined. | 1.5 |
| 7. Presence of actions covering key steps of the XR scenario | Actions cover essential steps of the scenario. | Actions are defined for all key steps. | Missing or irrelevant actions. | 1 |
| 8. Instruction per action with title and description | Each action includes an instruction with title/description. | Each action linked to an instruction with rdfs:label and rdfs:comment. | Action without instruction or missing title/description. | 1 |
| 9. Presence of XR augmentation effect with spatial anchoring | XR effect anchored for immersion. | Entity such as :VisualIndicator with anchoring (e.g., :hasPoi). | No XR effect or missing anchoring. | 1 |
| 10. Semantic coherence and logical structuring | Ontology is coherent and logically structured for XR pedagogy. | Coherent relations and logical organization (e.g., :startWith). | Contradictions or lack of structuring. | 2 |

# 5. EXPERIMENTAL RESULTS

## 5.1 Results – Mistral

The results for Mistral are presented in two tables: Table 3 details the performances obtained by configuration, while Table 4 provides a statistical summary. The intermediate calculations leading to these scores are provided in Appendix 9. These results serve as the basis of comparison with those obtained for the other model, DeepSeek.

***Table 3.*** *Mistral: performance summary by method*

| METHOD (MISTRAL) | RAW SCORE /10 | WEIGHTED SCORE /16 | NORMALIZED SCORE (/1) |
|---|---|---|---|
| CoT | 4/10 | 7.5/16 | 0.469 |
| 0-shot | 6/10 | 10.5/16 | 0.656 |
| RAG CoT | 7/10 | 12/16 | 0.750 |
| RAG 0-shot | 6/10 | 10.5/16 | 0.656 |
| Fine-Tuning CoT | 5/10 | 9/16 | 0.563 |
| Fine-Tuning 0-shot | 5/10 | 7/16 | 0.438 |

***Table 4.*** *Descriptive statistics of normalized qualitative scores for Mistral*

| n | Mean | Median | Min | Max | Range (Max−Min) | Std. Dev. | Q1 | Q3 | IQR (Q3−Q1) |
|---|---|---|---|---|---|---|---|---|---|
| 6 | 0.589 | 0.610 | 0.438 | 0.750 | 0.312 | 0.121 | 0.516 | 0.656 | 0.140 |

## 5.2 Results – DeepSeek

Following the same structure as for Mistral, the results for DeepSeek are presented in two parts: Table 5 summarizes the performances by configuration, while Table 4 synthesizes central tendency and dispersion indicators. Detailed calculations are provided in Appendix 10.

***Table 5.*** *DeepSeek: performance summary by method*

| METHOD (DEEPSEEK) | RAW SCORE /10 | WEIGHTED SCORE /16 | NORMALIZED SCORE (/1) |
|---|---|---|---|
| CoT | 5/10 | 8.5/16 | 0.531 |
| 0-shot | 5/10 | 9.5/16 | 0.594 |
| RAG CoT | 5/10 | 8.5/16 | 0.531 |
| RAG 0-shot | 4/10 | 7.5/16 | 0.469 |
| Fine-Tuning CoT | 4/10 | 7/16 | 0.438 |
| Fine-Tuning 0-shot | 4/10 | 7.5/16 | 0.469 |

***Table 4.*** *Descriptive statistics of normalized qualitative scores for DeepSeek*

| n | Mean | Median | Min | Max | Range (Max−Min) | Std. Dev. | Q1 | Q3 | IQR |
|---|---|---|---|---|---|---|---|---|---|
| 6 | 0.505 | 0.500 | 0.438 | 0.594 | 0.156 | 0.052 | 0.469 | 0.531 | 0.063 |

To provide an immediately comparable overview between the two models, Figure 5 directly contrasts the normalized qualitative scores obtained by DeepSeek and Mistral across the different tested methods.

## 5.3 Overall Performance Comparison

Figure 5 presents, for each method (CoT, 0-shot, RAG, Fine-Tuning), the weighted (normalized) qualitative score obtained by DeepSeek (blue) and Mistral (yellow), offering an immediately comparable overview.

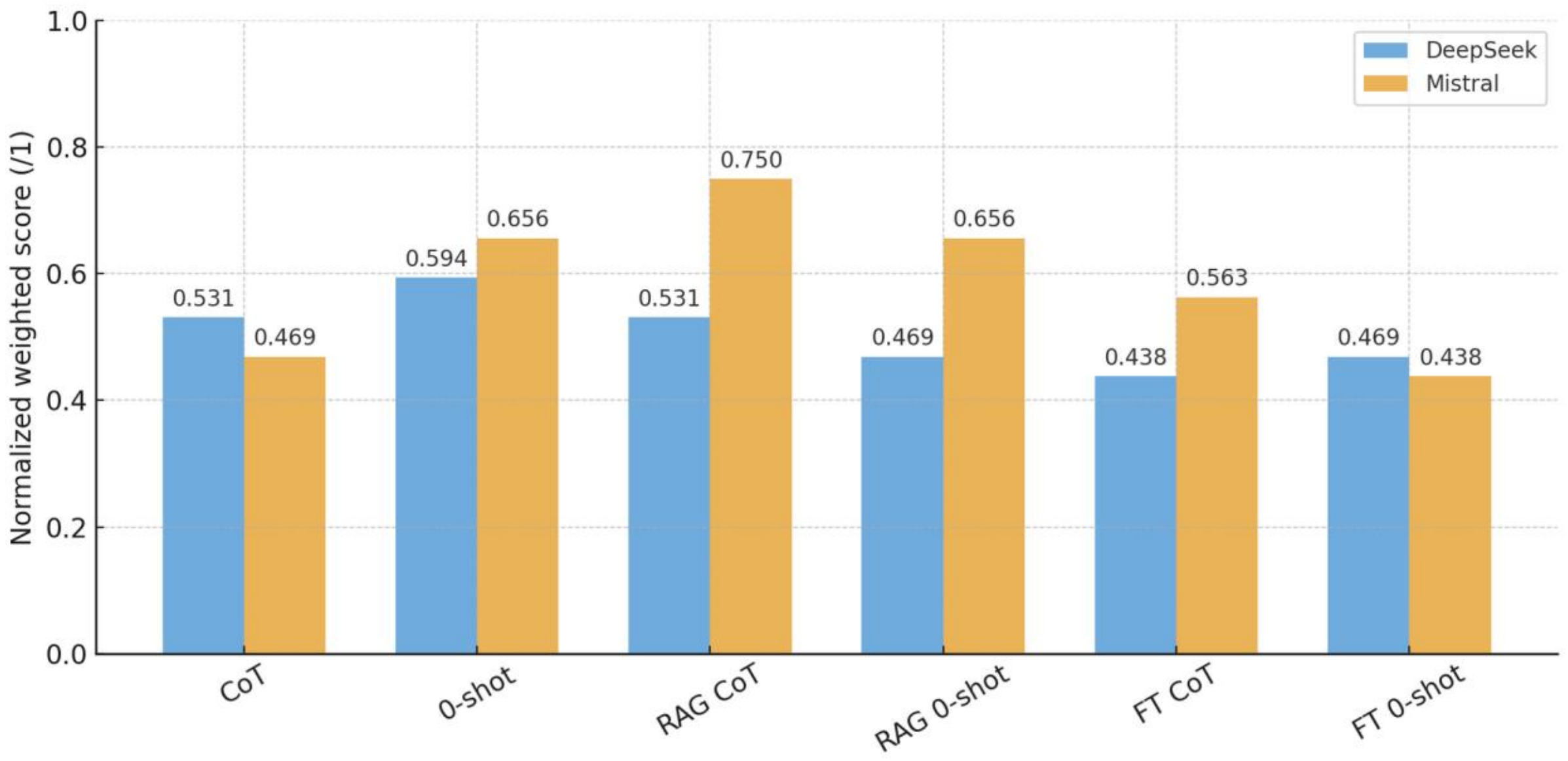

***Fig. 5.*** *Comparative results of Mistral and DeepSeek: normalized qualitative scores*

In summary, these results establish the relative positioning of the methods and models with respect to the qualitative evaluation grid. The highest score was obtained with the mistral model using a strategy combining CoT and RAG. The following section, dedicated to the Discussion, examines the observed differences in greater detail, analyzing their plausible causes and the methodological limitations, in order to derive operational recommendations.

# 6. DISCUSSION

This section analyzes the results obtained from the experiments, highlights the limitations of the study, and outlines future directions.

## 6.1 Analysis of Results

The main objective of this research was to identify the most effective hybridization among the tested strategies. To this end, two open-weight models (Mistral and DeepSeek) were evaluated under six distinct configurations. The ontologies generated were then subjected to a qualitative analysis using a weighted expert grid of ten binary criteria, normalized over the [0,1] interval. This approach enabled a systematic comparison of hybridization strategies, highlighting their respective capacities to ensure structural consistency and pedagogical readability in XR.

### 6.1.1 Overall and Comparative Performance

Based on normalized qualitative scores, several key findings emerge. First, Mistral achieved a higher average performance than DeepSeek (0.589 vs. 0.522), indicating an overall superiority in terms of ontology quality. Among the tested configurations, Mistral combined with RAG CoT stood out as the most effective, reaching a score of 0.75. Conversely, fine-tuning approaches yielded the lowest results, with scores dropping to 0.438, likely due to specific constraints that will be addressed later.

In terms of sensitivity to methods, Mistral exhibited greater variability: it benefited significantly from advanced strategies such as RAG CoT but performed less well without them. DeepSeek, on the other hand, demonstrated greater stability, although its overall performance plateaued at a lower level. Practically speaking, Mistral with RAG CoT emerged as the best observed compromise, while DeepSeek with CoT alone provided a stable but less optimal baseline.

### 6.1.2 Impact of Specific Methods

The integration of RAG improved the semantic coherence and structuring of the generated graphs. Using a FAISS vector index to inject relevant contextual segments ($n = 10$), RAG helped focus generation on key XR scenario elements aligned with ARLEM standards (IEEE 1589-2020). Although the complete set of ontologies could not be fully leveraged, this selective retrieval was sufficient to enhance semantic fidelity and structuring, making the ontologies more suitable for XR scenarios.

Fine-tuning, implemented via LoRA (PEFT) on a corpus of 10 description–ontology pairs, aimed to adapt the models (Mistral and DeepSeek) to RDF/OWL ontology generation. However, the results were mixed, with only limited improvements in formal structuring. While this method attempted to capture complex semantic relations, its performance remained below that of RAG, particularly in terms of precision and coherence, reflecting difficulties in generalizing from such a restricted corpus.

These results partially support the initial hypothesis, inspired by Saeedizade and Blomqvist (2024)(Saeedizade & Blomqvist, 2024), that methods incorporating structured context (such as RAG) outperform simple prompting in ontology generation. Their study showed that GPT-4, using techniques such as CoT, Graph of Thoughts, and Decomposed Prompting, could generate OWL suggestions comparable to those of novice modelers from ontology stories and Competency Questions (CQs). Although they did not test fine-tuning (proposed as a future direction), our experiment included it alongside RAG. Thus, the Mistral + RAG CoT configuration, with a qualitative score of 0.75, confirms the effectiveness of structured approaches, while fine-tuning showed limited performance, suggesting that the hypothesis is validated for RAG but requires adjustments for fine-tuning.

## 6.2 Study Limitations

Despite the contributions of this research, several limitations (mentioned throughout the text and briefly noted above) shaped the results and scope of the experimentation. These constraints, linked to methodological, technical, and operational factors, explain the gap between the initial ambition (to explore a wide range of configurations) and the approaches ultimately implemented.

### 6.2.1 Methodological Limitations

#### a) Evaluation constraints

Initially, the ambition was to complement evaluation with a quantitative approach, but the methodology was restricted to a weighted qualitative grid, albeit structured and expert-based. This relied on subjective choices for weighting criteria, introducing potential bias. The absence of inter-rater validation (multiple experts) further limited robustness despite the clarity of the indicators. Collaborative validation and advanced semantic metrics could help better capture the value of generated graphs.

#### b) Corpus limitations for fine-tuning

The fine-tuning training corpus was limited to ten examples. Despite the length of the scripts, this lack of diversity compromised robustness and hindered generalization. Sensitivity to hyperparameters (e.g., learning rate, training duration) amplified variability, corroborating Mateiu and Groza’s (Mateiu & Groza, 2023) conclusion on the importance of large and diverse datasets in ontology engineering.

#### c) Output structure

The assumption was to comply the knowledge graph used as input or output to the IEEE ARLEM standard. As this standard has no official ontological translation, we made our own. This represent a first limitations it has not been validated by community. Furthermore, during the creation of the ontologies that translate IEEE ARLEM and then creating the corpus that serve a referential for the evaluation, it was noted the resulting knowledge graph was relatively complex for simple (and relatively linear) scenario. This raises questions about the influence of the complexity of the ontology used as a reference on the quality of the responses produced by the LLM.

### 6.2.1 Technical Constraints

#### a) Hardware constraints and input size

Experiments were limited by resources: a single NVIDIA RTX 4090 GPU (16 GB VRAM) and input ontologies averaging 45,000 characters, even for modest cases. This combination frequently saturated GPU memory, producing “Out of Memory” errors. Switching to CPU bypassed these failures but substantially increased inference times. Despite optimizations (4-bit quantization, Flash Attention, segmented CUDA memory allocation), some executions still failed due to excessive RAM consumption from large input/output sequences.

#### b) Impact on tested configurations

These hardware constraints prevented evaluation of variants such as 1-shot and 2-shot approaches and the Llama-3.1-8B-Instruct model, reducing configuration diversity. For RAG, the parameter $n$ (top-k retrieved segments) was limited to 10, injecting only critical reference graph segments without GPU overload. While this preserved ontology coherence, it reduced contextual coverage.

### 6.2.3 Operational Constraints

#### a) Unpredictability of generation times

Inference times were prolonged by the non-deterministic behavior of some models, which sometimes produced repetitive loops. Early stopping based on recurrent word detection risked truncating valid graphs; hence, an open-ended mode was preferred, ensuring output integrity but at the cost of unpredictability. In some cases, particularly with fine-tuned models, semantically correct graphs initially continued generating until the token limit, yielding unusable outputs and worsening delays. This limitation suggests integrating ontology-specific stop tokens to preserve validity while improving time predictability.

## 6.3 Future Directions

To overcome the identified limitations and maximize the potential of LLM–ontology hybridization, several avenues should be pursued, focusing on technical resources, data, and methodological innovations.

### 6.3.1 Strengthening Computational Resources

For this type of research, more powerful machines with larger VRAM are essential to support bigger, more sophisticated models. Such resources would enable effective handling of long inputs (as required for 1-shot and 2-shot experiments or higher n values in RAG) while reducing inference times. Extended memory would also allow the use of complete, non-reduced, or enriched reference ontologies, fostering the generation of richer and more accurate graphs better suited to XR scenario complexity.

### 6.3.2 Enriching and Diversifying the Training Corpus

Expanding the fine-tuning corpus is a priority to improve robustness and generalization. By incorporating diverse XR scenarios covering different contexts, complexity levels, and interaction formats, models could better address a variety of needs and optimize performance in novel cases.

### 6.3.3 Towards the Integration of Vision-Language Models (VLMs)

An innovative direction is to explore Vision-Language Models (VLMs), which combine textual and visual information. In XR, where spatial and visual grounding is crucial, VLMs could enrich ontology generation by incorporating immersive elements (screenshots, visual annotations, 3D representations). As noted by Behravan and Gračanin (Behravan & Gračanin, 2025), VLMs improve semantic contextualization via visual cues, enhancing graph precision and relevance. Using RDF/OWL graph images as inputs could further reduce textual load and memory demands while training models to generate, adapt, or extend ontologies directly from visualizations.

# 7. CONCLUSION

This research investigated the hybridization of large language models (LLMs) and ontologies for the automated generation of XR learning scenarios. By comparing two open-weight models (Mistral and DeepSeek) across multiple configurations (prompt-based, RAG, and fine-tuned) the study highlighted the strengths and weaknesses of current approaches.

The results demonstrated that structured hybridizations, particularly the combination of Mistral model and prompting strategy using Chain of Thought with RAG, achieved the best performance in terms of semantic coherence and pedagogical structuring, reaching a normalized qualitative score of 0.75. Conversely, fine-tuning approaches, constrained by a limited corpus, produced weaker outcomes, underscoring the difficulty of generalizing from small-scale datasets. These findings partially confirm the hypothesis that context-grounded strategies outperform simple prompting, while also revealing the challenges of adapting fine-tuned models in resource-constrained environments.

The study is not without limitations: reliance on qualitative evaluation, restricted hardware capacity, and a reduced training corpus limited the diversity of tested configurations and the robustness of conclusions. Nonetheless, the analysis provides valuable insights into the methodological trade-offs of AI–ontology coupling for XR.

Future research should build on the present findings by augmenting computational capacity and broadening fine-tuning corpora to encompass a wider range of educational contexts. As noted in earlier studies, reliance solely on language models may be insufficient (Linares-Pellicer et al., 2025),; therefore, agentic approaches warrant exploration as an alternative avenue of investigation. To address inconsistencies between generated narratives and the three-dimensional content incorporated within XR applications, subsequent experiments could employ multimodal architectures such as Vision-Language Models (VLMs). Pursuing these directions is expected to increase the scalability, precision, and pedagogical relevance of automatically constructed XR ontologies, thereby advancing their practical deployment in immersive training platforms.

## ACKNOWLEDGEMNTS

The authors would like to thank the EMPP research department at the Université de Lorraine for the funding that made this work possible.

## CRediT

**Gabrielle Caneval**: Software, Investigation, Visualization, Writing - Original Draft. **Alex Gabriel**: Conceptualization, Methodology, Validation, Resources, Writing - Review & Editing, Supervision, Funding acquisition.

*Funding: This work was supported by the EMPP scientific center at the Université de Lorraine*

# APPENDIX

*Tableau A1. Keyword combinations used for the systematic literature search*

| DOMAIN | KEYWORDS |
| --- | --- |
| **AI + XR** | ("text to world" OR "Artificial Intelligence" OR "AI" OR "Large Language Model" OR "LLM" OR "GPT" OR "BERT" OR "T5" OR "transformer model" OR "prompt engineering" OR "prompt design" OR "prompt template" OR "fine-tuning" OR "model fine-tuning" OR "transfer learning" OR "Retrieval-Augmented Generation" OR "RAG" OR "semantic retrieval") AND ("virtual world" OR "virtual environment" OR "XR" OR "Extended Reality" OR "Virtual Reality" OR "VR" OR "Augmented Reality" OR "AR" OR "Mixed Reality" OR "MR" OR "immersive environment" OR "3D simulation" OR "interactive scenario" OR "training simulation" OR "virtual training" OR "WebXR") |
| **AI + Ontologies** | ("text to world" OR "Artificial Intelligence" OR "AI" OR "Large Language Model" OR "LLM" OR "GPT" OR "BERT" OR "T5" OR "transformer model" OR "prompt engineering" OR "prompt design" OR "prompt template" OR "fine-tuning" OR "model fine-tuning" OR "transfer learning" OR "Retrieval-Augmented Generation" OR "RAG" OR "semantic retrieval") AND ("graph based " OR "ontology based " OR "Graph generator" OR "Graph completion" OR "metamodeling" OR "ontology" OR "ontologies" OR "ontology generation" OR "ontology learning" OR "knowledge graph" OR "knowledge graphs" OR "RDF" OR "OWL" OR "semantic graph" OR "semantic modeling" OR "graph-based modeling" OR "knowledge representation" OR "linked data") |
| **XR + Ontologies** | ("virtual world" OR "virtual environment" OR "XR" OR "Extended Reality" OR "Virtual Reality" OR "VR" OR "Augmented Reality" OR "AR" OR "Mixed Reality" OR "MR" OR "immersive environment" OR "3D simulation" OR "interactive scenario" OR "training simulation" OR "virtual training" OR "WebXR") AND ("graph based " OR "ontology based " OR "Graph generator" OR "Graph completion" OR "metamodeling" OR "ontology" OR "ontologies" OR "ontology generation" OR "ontology learning" OR "knowledge graph" OR "knowledge graphs" OR "RDF" OR "OWL" OR "semantic graph" OR "semantic modeling" OR "graph-based modeling" OR "knowledge representation" OR "linked data") |
| **AI + XR + Ontologies** | ("text to world" OR "Artificial Intelligence" OR "AI" OR "Large Language Model" OR "LLM" OR "GPT" OR "BERT" OR "T5" OR "transformer model" OR "prompt engineering" OR "prompt design" OR "prompt template" OR "fine-tuning" OR "model fine-tuning" OR "transfer learning" OR "Retrieval-Augmented Generation" OR "RAG" OR "semantic retrieval") AND ("virtual world" OR "virtual environment" OR "XR" OR "Extended Reality" OR "Virtual Reality" OR "VR" OR "Augmented Reality" OR "AR" OR "Mixed Reality" OR "MR" OR "immersive environment" OR "3D simulation" OR "interactive scenario" OR "training simulation" OR "virtual training" OR "WebXR") AND ("graph based " OR "ontology based " OR "Graph generator" OR "Graph completion" OR "metamodeling" OR "ontology" OR "ontologies" OR "ontology generation" OR "ontology learning" OR "knowledge graph" OR "knowledge graphs" OR "RDF" OR "OWL" OR "semantic graph" OR "semantic modeling" OR "graph-based modeling" OR "knowledge representation" OR "linked data") |